\pdfoutput=1
\documentclass[10pt,letterpaper]{article}

\usepackage[utf8]{inputenc}
\usepackage[T1]{fontenc}
\usepackage[
  letterpaper,
  textwidth=5.5in,
  textheight=9in,
  top=1in,
  centering
]{geometry}
\usepackage{times}
\usepackage{microtype}

\usepackage{amsmath,amssymb,bm}
\usepackage{graphicx}
\usepackage{booktabs}
\usepackage{multirow}
\usepackage{algorithm}
\usepackage[noend]{algpseudocode}
\usepackage{wrapfig}
\usepackage[table]{xcolor}
\usepackage{enumitem}
\usepackage{titlesec}
\usepackage{caption}
\usepackage[numbers,sort&compress]{natbib}

\definecolor{citeblue}{rgb}{0.08,0.28,0.58}
\definecolor{bestblue}{RGB}{225,236,250}
\definecolor{secondgray}{RGB}{228,228,228}

\usepackage[
  colorlinks=true,
  linkcolor=citeblue,
  citecolor=citeblue,
  urlcolor=citeblue,
  breaklinks=true
]{hyperref}
\usepackage[capitalize,noabbrev]{cleveref}
\crefname{section}{Section}{Sections}
\Crefname{section}{Section}{Sections}
\crefname{table}{Table}{Tables}
\Crefname{table}{Table}{Tables}
\crefname{figure}{Figure}{Figures}
\Crefname{figure}{Figure}{Figures}
\crefname{algorithm}{Algorithm}{Algorithms}
\Crefname{algorithm}{Algorithm}{Algorithms}
\crefname{equation}{Eq.}{Eqs.}
\Crefname{equation}{Equation}{Equations}

\setlist[itemize]{leftmargin=1.4em,itemsep=2pt,topsep=3pt,parsep=0pt}
\titleformat{\section}{\large\bfseries}{\thesection}{0.8em}{}
\titleformat{\subsection}{\normalsize\bfseries}{\thesubsection}{0.7em}{}
\titlespacing*{\section}{0pt}{1.15em plus 0.2em minus 0.1em}{0.45em}
\titlespacing*{\subsection}{0pt}{0.85em plus 0.15em minus 0.1em}{0.3em}
\titlespacing*{\paragraph}{0pt}{0.55em}{0.7em}

\newcommand{\best}[1]{%
  \begingroup
  \setlength{\fboxsep}{2pt}%
  \colorbox{bestblue}{#1}%
  \endgroup
}
\newcommand{\second}[1]{%
  \begingroup
  \setlength{\fboxsep}{2pt}%
  \colorbox{secondgray}{#1}%
  \endgroup
}

\newcommand{\blfootnote}[1]{%
  \begingroup
  \renewcommand\thefootnote{}%
  \footnote{#1}%
  \addtocounter{footnote}{-1}%
  \endgroup
}

\begin{document}

\vbox{%
  \hsize\textwidth
  \linewidth\hsize
  \vskip 0.05in
  \hrule height 4pt
  \vskip 0.22in
  \centering
  {\LARGE\bfseries DriveOPD: Multi-Teacher On-Policy Distillation\\[0.15em]
  for Closed-Loop Autonomous Driving\par}
  \vskip 0.24in
  \hrule height 1pt
  \vskip 0.22in
  {\normalsize\bfseries
    Yubing Gao$^{1,2,*}$,\;
    Rui Cai$^{1,*}$,\;
    Qifeng Li$^{1,3}$,\;
    Zhiliu Liu$^{1,2}$,\;
    Xinyan Chen$^{1,2}$,\\[0.2em]
    Sizhuo Zhou$^{2}$,\;
    Neng Zhang$^{4}$,\;
    Hang Xu$^{4}$,\;
    Xiaosong Jia$^{5}$,\;
    Junchi Yan$^{1,2,\dagger}$\par}
  \vskip 0.08in
  {\small
    $^{1}$Shanghai Jiao Tong University\quad
    $^{2}$Shanghai Innovation Institute\quad
    $^{3}$Beijing Zhongguancun Academy\\[0.18em]
    $^{4}$Yinwang Intelligent Technology Co., Ltd.\quad
    $^{5}$Fudan University\par}
  \vskip 0.24in
}
\blfootnote{$^{*}$Equal contribution. $^{\dagger}$Corresponding author.}

\begin{center}
  {\large\bfseries Abstract}
\end{center}
\vspace{-0.25em}
\begin{list}{}{%
  \setlength{\leftmargin}{0.45in}%
  \setlength{\rightmargin}{0.45in}%
  \setlength{\topsep}{0pt}%
  \setlength{\partopsep}{0pt}%
}
\item\relax
Combining the complementary strengths of multiple driving experts trained via reinforcement learning (RL) offers an appealing route to a unified planner with strong closed-loop performance.
However, inefficient exploration complicates expert training, while distribution shifts hinder closed-loop capability transfer.
We propose \textbf{DriveOPD}, an efficient framework that enables specialized policy improvement and closed-loop capability consolidation for flow-matching planners.
\textbf{DriveOPD} introduces structured exploration in second-order-difference space, inducing temporally correlated trajectory perturbations for efficient RL.
Using this strategy, we first train specialized experts on scenario subsets identified by distinct failure modes.
Their complementary capabilities are then distilled into a unified student planner through closed-loop multi-teacher on-policy distillation (OPD).
Experts supervise the student at both the environment states induced by its driving decisions and the intermediate flow states visited during trajectory generation.
Efficient optimization is achieved through single-point flow approximation for RL and local velocity-field matching for OPD, without backpropagating through full flow integration.
Experiments on nuPlan and interPlan demonstrate state-of-the-art planning performance, with \textbf{DriveOPD} outperforming the strongest prior methods by \textbf{4.84/2.28} points (NR/R) on Test14-hard and \textbf{3.41/7.09} points on interPlan10/Full.
\end{list}
\vspace{0.5em}

\section{Introduction}
\label{sec:intro}

A proficient driving planner must reconcile safety, comfort, efficiency, and rule compliance within a unified policy.
Conventional imitation learning (IL) planners~\cite{cheng2024rethinking,scheel2022urban} struggle to handle this trade-off because their unimodality assumption often leads to mode averaging. Recent generative planners enable multimodal decision-making~\cite{zheng2025diffusion,tan2026flow,wang2025flowdrive}. However, greater behavioral expressiveness alone does not ensure reliable closed-loop performance. These planners are predominantly trained to imitate offline demonstrations and thus remain susceptible to covariate shift and compounding errors during closed-loop evaluation.

\begin{figure}[t]
  \centering
  \includegraphics[width=\linewidth]{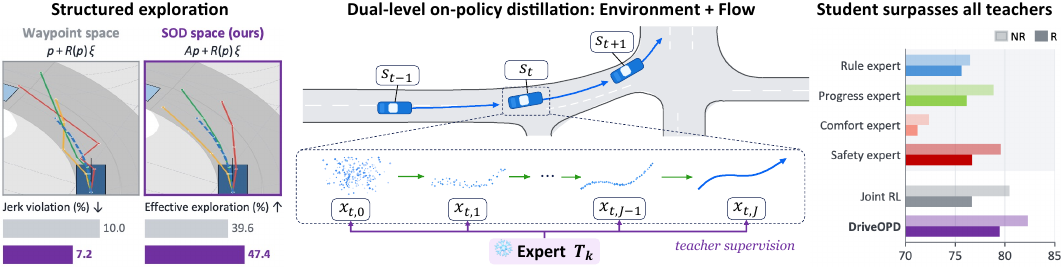}
  \caption{\textbf{Overview of DriveOPD.}
  \textbf{Left:} SOD-space exploration induces temporally coherent trajectories, reducing jerk violations and improving effective exploration.
  \textbf{Middle:} Closed-loop multi-teacher OPD provides expert supervision at student-induced environment and flow states.
  \textbf{Right:} The distilled student outperforms four specialized experts and the Joint RL generalist on Test14-hard.}
  \label{fig:teaser}
\end{figure}

Reinforcement learning (RL) offers a promising solution by optimizing driving performance through closed-loop feedback.
However, achieving an optimal trade-off among heterogeneous driving objectives through joint RL optimization is challenging, as these objectives can induce competing learning signals.
For example, in the same driving state, pursuing a higher efficiency reward may compromise safety or comfort metrics, and vice versa.
Consequently, jointly training a single policy with RL across all scenarios makes it difficult to achieve sufficient improvements across all driving capabilities.
An alternative is to train specialized policies targeting distinct failure modes and consolidate their complementary strengths into a unified planner.
Extending this paradigm to generative driving planners, however, raises two fundamental challenges: \textbf{how to efficiently optimize specialized policies} and \textbf{how to consolidate their capabilities while ensuring reliable closed-loop performance}.

Addressing the first challenge hinges on making RL exploration more efficient for generative trajectory planners.
A planned trajectory consists of temporally dependent waypoints, making naive waypoint-space exploration inefficient. Independent waypoint perturbations can disrupt temporal consistency and produce dynamically implausible trajectories.
Existing approaches often employ auxiliary policy components or additional optimization branches to support RL fine-tuning of generative planners~\cite{su2026rfs,yuan2025policy,ankile2025imitation,li2026plannerrft}.
Moreover, the interplay between iterative flow generation and sequential decision-making complicates closed-loop policy optimization, as exact likelihood evaluation and backpropagation through numerical integration can be costly~\cite{yang2026policyflow,mcallister2026flow,zhang2026reinflow}.
\emph{Efficient RL therefore requires both structured exploration that respects temporal dependencies and optimization that avoids differentiating through full flow integration.}

The key to addressing the second challenge lies in distilling the complementary capabilities of multiple experts through closed-loop interaction.
Mixture-of-experts requires maintaining multiple experts during inference, while conventional offline distillation suffers from distribution mismatch.
Recent work on image generation has demonstrated the potential of on-policy distillation (OPD) to consolidate specialized generative models~\cite{li2026diffusionopd,fang2026flow}.
However, autonomous driving introduces an additional source of distribution shift beyond the generative process itself. The student's driving decisions influence its future environment states.
Thus, matching expert behavior only within the generative process cannot fully account for the student's closed-loop execution.
\emph{Effective consolidation should therefore provide expert supervision at both the environment states induced by the student's driving decisions and the intermediate flow states visited during trajectory generation.}

We propose \textbf{DriveOPD}, \textbf{a closed-loop multi-teacher on-policy distillation framework} to efficiently consolidate the driving capabilities of multiple RL experts into a unified policy (\cref{fig:teaser}).
In the first stage, DriveOPD introduces \textbf{structured exploration in second-order-difference space}, which produces temporally coherent trajectory variations.
Compared with waypoint-space exploration, this strategy reduces kinematic violations and increases exploration effectiveness, improving both RL convergence and planning performance.
Using this strategy, we train RL specialists on disjoint scenario subsets categorized by closed-loop failure modes, enabling targeted improvement of distinct driving capabilities.
In the second stage, we consolidate these complementary capabilities through \textbf{closed-loop multi-teacher OPD}.
The student performs closed-loop rollouts, and the corresponding expert supervises its intermediate flow states at student-visited environment states.
Across both stages, efficient optimization is achieved by single-point flow approximation for RL and local velocity-field matching for OPD, bypassing explicit density evaluation and backpropagation through numerical integration.

DriveOPD is evaluated on the nuPlan and interPlan benchmarks, outperforming the strongest prior methods by \textbf{4.84/2.28} points (NR/R) on Test14-hard and \textbf{3.41/7.09} points on interPlan10/Full.
Experiments demonstrate that each RL specialist achieves stronger targeted driving capabilities than the joint RL generalist. DriveOPD effectively consolidates these capabilities into a single planner, achieving gains of 1.84/2.82 points over the joint RL generalist on Test14-hard (NR/R). Ablation studies validate the effectiveness of structured exploration and closed-loop distillation.

Our main contributions are summarized as follows:
\begin{itemize}
\item We propose \textbf{DriveOPD}, \textbf{a closed-loop multi-teacher on-policy distillation framework} to consolidate the driving capabilities of multiple RL experts into a unified planner, with teacher supervision at both student-induced environment states and intermediate flow states.
\item We introduce structured exploration in second-order-difference space, which \textbf{enables efficient RL fine-tuning for flow-matching planners}.
\item Based on DriveOPD, we introduce an efficient flow-matching planner which achieves \textbf{\textit{state-of-the-art} planning performance on nuPlan and interPlan}.
\end{itemize}

\section{Related Work}
\label{sec:related}

\paragraph{Reinforcement learning for driving planners.}
RL enables direct optimization of driving performance through closed-loop interaction.
CaRL~\cite{jaeger2025carl} scales PPO through simplified reward design.
CarPlanner~\cite{zhang2025carplanner} enables large-scale RL with consistent autoregressive trajectory generation, while Plan-R1~\cite{tang2026plan} fine-tunes a tokenized autoregressive planner with rule-based rewards.
PlannerRFT~\cite{li2026plannerrft} adopts dual-branch optimization to guide denoising exploration in diffusion planners.
More broadly, DDPO and DPPO~\cite{black2024training,ren2025diffusion} optimize diffusion policies through policy gradients over the denoising process.
For flow-matching policies, ReinFlow~\cite{zhang2026reinflow} introduces learnable noise for tractable likelihood computation, while FPO and PolicyFlow~\cite{mcallister2026flow,yang2026policyflow} enable policy optimization without exact likelihood evaluation.
In contrast to approaches using auxiliary exploration policies or separate optimization branches, DriveOPD performs structured exploration directly, enabling efficient RL fine-tuning of flow-matching planners under closed-loop sequential decision-making.

\paragraph{Policy distillation.}
Policy distillation transfers expert knowledge into deployable students, as demonstrated in autonomous driving with privileged teachers~\cite{chen2020learning}.
It can also consolidate multiple task-specific RL policies into a shared policy~\cite{rusu2015policy,teh2017distral}.
For sequential decision-making, DAgger~\cite{ross2011reduction} and Roach~\cite{zhang2021end} mitigate distribution shift through expert supervision on learner-visited states.
OPTED~\cite{da2026opted} distills a privileged RL teacher at student-visited environment states, supervising trajectory outputs rather than intermediate flow states.
In language models, OPD uses teacher feedback on student-generated sequences with KL-based objectives~\cite{agarwal2024policy,gu2023minillm,thinkingmachines2025opd}.
DiffusionOPD~\cite{li2026diffusionopd} and Flow-OPD~\cite{fang2026flow} focus on image generation and consolidate task-specific RL teachers by supervising students along their own generative paths, without closed-loop environment interaction.
In contrast, DriveOPD consolidates multiple failure-specific RL experts through on-policy supervision at both student-induced environment states and intermediate flow states, addressing distribution shift across closed-loop decision-making and trajectory generation.

\section{Method}
\label{sec:method}

\subsection{Overview}
\label{sec:method_overview}

\begin{wrapfigure}{r}{0.47\linewidth}
  \vspace{-8pt}
  \centering
  \includegraphics[width=\linewidth]{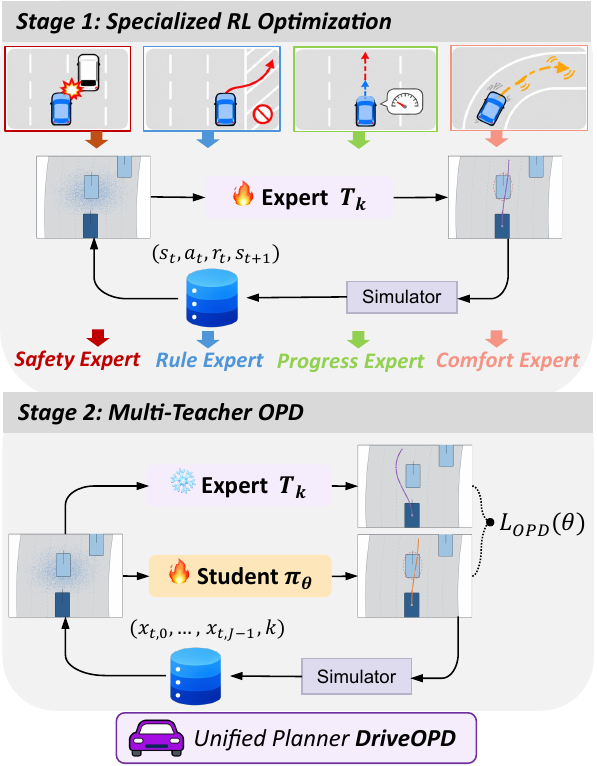}
  \caption{\textbf{Framework of DriveOPD.} Stage 1 trains specialized RL experts with SOD exploration (\cref{alg:sod_rl}). Stage 2 distills frozen experts into a unified student via closed-loop OPD (\cref{alg:driveopd}).}
  \label{fig:framework}
  \vspace{-6pt}
\end{wrapfigure}

Driving scenarios exhibit heterogeneous failure modes, including collisions, rule violations, insufficient progress, and uncomfortable maneuvers. DriveOPD improves these individual driving capabilities and consolidates them into a unified planner.
As illustrated in \cref{fig:framework}, DriveOPD consists of two stages.
First, we partition driving scenarios according to the closed-loop failure modes and train an RL specialist for each subset using second-order-difference-space exploration (\cref{sec:method_sod}).
Second, we distill the experts' complementary capabilities into a single student through multi-teacher OPD. The experts supervise the student at the environment states and intermediate flow states visited during the student's own rollouts (\cref{sec:method_opd}).

\subsection{RL in Second-Order-Difference Space}
\label{sec:method_sod}

\paragraph{Structured exploration.}
Effective exploration in trajectory space remains challenging during RL fine-tuning.
Independent waypoint perturbations can disrupt temporal consistency, yielding dynamically implausible trajectories and reducing sample efficiency.
Existing approaches often rely on auxiliary policy components or additional optimization branches~\cite{ankile2025imitation,li2026plannerrft,su2026rfs,yuan2025policy}.
We instead perform structured exploration in second-order-difference (SOD) space to induce temporally correlated trajectory perturbations.

Given a planned future trajectory
$\mathbf p=\varphi_1(\mathbf z;o,\theta)$ in the ego-centric frame, we define an invertible linear transformation $A$ mapping the trajectory to SOD space:
\begin{equation}
    (A\mathbf p)_n = \mathbf p_n - 2\mathbf p_{n-1} + \mathbf p_{n-2},
    \label{eq:second_difference}
\end{equation}
for $n=1,\ldots,T$, where $\mathbf p_0=\mathbf p_{-1}=\mathbf 0$ and $T$ is the planning horizon.
For $n\geq 2$, these differences are proportional to acceleration. $A$ is lower triangular with unit determinant.

To account for local trajectory geometry, we perform anisotropic exploration in trajectory-aligned tangent--normal frames.
Unlike the fixed ego-centric frame, these local frames adapt to the varying direction of the planned trajectory.
Specifically, we estimate the local heading $\psi_n$ at each waypoint and construct a block-diagonal rotation matrix $R(\mathbf p)=\operatorname{blkdiag}(R_1,\ldots,R_T)$, where
\begin{equation}
    R_n=\begin{bmatrix}
        \cos\psi_n & -\sin\psi_n\\
        \sin\psi_n & \cos\psi_n
    \end{bmatrix}.
    \label{eq:rotation}
\end{equation}
Each $R_n$ maps local tangent--normal perturbations to ego-centric coordinates.

We sample Gaussian noise $\boldsymbol\xi\sim\mathcal N(\mathbf0,\boldsymbol\Sigma)$ with block-diagonal covariance $\boldsymbol\Sigma=\operatorname{blkdiag}(\boldsymbol\Sigma_1,\ldots,\boldsymbol\Sigma_T)$, where $\boldsymbol\Sigma_n=\operatorname{diag}(\sigma_{\parallel,n}^{2},\sigma_{\perp,n}^{2})$.
The longitudinal and lateral noise variances are positive and decrease with the waypoint index.
We perturb the SOD representation as
\begin{equation}
    \mathbf a=A\mathbf p+R(\mathbf p)\boldsymbol\xi.
    \label{eq:sod_explore}
\end{equation}
The corresponding trajectory is reconstructed as $A^{-1}\mathbf a$, yielding the perturbation $\Delta\mathbf p=A^{-1}R(\mathbf p)\boldsymbol\xi$.
Here, $R(\mathbf p)$ aligns anisotropic noise with local trajectory directions and $A^{-1}$ induces temporal correlations among waypoint displacements, enabling structured exploration.

\paragraph{Efficient flow-based policy optimization.}
\cref{eq:sod_explore} induces a conditional Gaussian policy in SOD space:
\begin{equation}
    \pi_\theta(\mathbf a\mid o,\mathbf z)
    =\mathcal N\!\left(
        \mathbf a;\;
        A\varphi_1(\mathbf z;o,\theta),\;
        C_\theta
    \right),
    \label{eq:sod_policy}
\end{equation}
where $C_\theta=R(\varphi_1(\mathbf z;o,\theta))\boldsymbol\Sigma R(\varphi_1(\mathbf z;o,\theta))^\top$.
Computing exact PPO importance ratios requires flow ODE integration~\cite{lipman2022flow}, and differentiating through it is expensive and unstable~\cite{mcallister2026flow,yang2026policyflow}.
Following PolicyFlow~\cite{yang2026policyflow}, we approximate the endpoint shift using the velocity-field difference at a randomly sampled flow time.

\begin{wrapfigure}{r}{0.51\linewidth}
  \vspace{-8pt}
  \begin{minipage}{\linewidth}
  \hrule height 0.8pt\vspace{2pt}
  \captionsetup{type=algorithm,font=footnotesize,labelfont=bf,skip=2pt,singlelinecheck=false}
  \captionof{algorithm}{RL in Second-Order-Difference Space}\label{alg:sod_rl}
  \vspace{1pt}\hrule height 0.4pt\vspace{2pt}
  \scriptsize\setlength{\baselineskip}{8.8pt}
  \begin{algorithmic}[1]
  \Require Pretrained $\theta$, value net $V_\omega$, covariance $\boldsymbol\Sigma$, simulator $\mathcal E$, iters $N_{\mathrm{RL}}$, horizon $H$, epochs $K_{\mathrm{RL}}$
  \For{$i=1,\ldots,N_{\mathrm{RL}}$}
      \State $\hat\theta\gets\theta$, $\mathcal B\gets\emptyset$, $s_0\sim\mathcal E.\mathrm{reset}()$
      \For{$t=0,\ldots,H-1$}
          \State Extract observation $o_t$ from $s_t$
          \State Sample $\mathbf z_{t}\sim\mathcal N(\mathbf 0,I)$
          \State $\hat{\mathbf p}_t\gets\varphi_1(\mathbf z_{t};o_t,\hat\theta)$
          \State $\hat R_t\gets R(\hat{\mathbf p}_t)$,\; $\boldsymbol\xi_t\sim\mathcal N(\mathbf0,\boldsymbol\Sigma)$
          \State $\mathbf a_t\gets A\hat{\mathbf p}_t+\hat R_t\boldsymbol\xi_t$,\; $\tilde{\mathbf p}_t\gets A^{-1}\mathbf a_t$
          \State $s_{t+1},r_t\gets\mathcal E.\mathrm{step}(\tilde{\mathbf p}_t)$
          \State Store $(s_t,o_t,\mathbf z_{t},\mathbf a_t,\hat{\mathbf p}_t,\hat R_t,r_t)$ in $\mathcal B$
      \EndFor
      \State Compute GAE advantages $\{\hat{\mathcal A}_t\}$
      \For{$e=1,\ldots,K_{\mathrm{RL}}$}
          \ForAll{transitions in $\mathcal B$}
              \State Sample $u\sim\mathcal U(0,1)$
              \State $\widetilde{\mathbf x}_{u}\gets(1-u)\mathbf z_{t}+u\hat{\mathbf p}_t$
              \State $\delta\mathbf v_{\theta}\gets\mathbf v_\theta(\widetilde{\mathbf x}_{u},u;o_t)-\mathbf v_{\hat\theta}(\widetilde{\mathbf x}_{u},u;o_t)$
              \State Compute $\widetilde r_{\theta}$ via Eq.~\eqref{eq:ratio}
          \EndFor
          \State Update $\theta$ via Eq.~\eqref{eq:ppo}, $\omega$ by value reg.
      \EndFor
  \EndFor
  \State \Return Fine-tuned planner parameters $\theta$
  \end{algorithmic}
  \vspace{2pt}\hrule height 0.8pt
  \end{minipage}
  \vspace{-8pt}
\end{wrapfigure}

Let $\hat\theta$ denote the frozen policy parameters used for rollout collection, and let $\hat{\mathbf p}=\varphi_1(\mathbf z;o,\hat\theta)$.
We sample $u\sim\mathcal U(0,1)$ and construct an interpolation point $\widetilde{\mathbf x}_u=(1-u)\mathbf z+u\hat{\mathbf p}$.
The corresponding velocity difference is $\delta\mathbf v_\theta=v_\theta(\widetilde{\mathbf x}_u,u;o)-v_{\hat\theta}(\widetilde{\mathbf x}_u,u;o)$.
The policy mean shift $A(\varphi_1(\mathbf z;o,\theta)-\hat{\mathbf p})$ is approximated by $A\delta\mathbf v_\theta$.

Since the covariance serves only as a prescribed exploration mechanism and the exploration noise is disabled at inference, we focus optimization on the policy mean.
Accordingly, we freeze the rollout tangent--normal frames and covariance during PPO updates, $\hat R=R(\hat{\mathbf p})$, $\hat C=\hat R\boldsymbol\Sigma\hat R^\top$. With $\hat{\boldsymbol\mu}=A\hat{\mathbf p}$, the resulting surrogate importance ratio is
\begin{equation}
    \widetilde r_\theta
    =\frac{\mathcal N(\mathbf a-\hat{\boldsymbol\mu};\,A\delta\mathbf v_\theta,\,\hat C)}
          {\mathcal N(\mathbf a-\hat{\boldsymbol\mu};\,\mathbf0,\,\hat C)}.
    \label{eq:ratio}
\end{equation}
This approximation avoids differentiating through full flow integration.
The policy is optimized by maximizing the PPO clipped objective~\cite{schulman2017proximal} with GAE advantages $\hat{\mathcal A}$~\cite{schulman2015high}:
\begin{equation}
    \mathcal J_{\mathrm{PPO}}(\theta)
    =\mathbb E\left[
    \min\left(
        \widetilde r_\theta\hat{\mathcal A},\,
        \mathrm{clip}(\widetilde r_\theta,1-\epsilon,1+\epsilon)\hat{\mathcal A}
    \right)
    \right].
    \label{eq:ppo}
\end{equation}

\subsection{Closed-Loop Multi-Teacher OPD}
\label{sec:method_opd}

\paragraph{Failure-mode experts.}
Driving scenarios exhibit heterogeneous failure modes that require distinct behavioral adjustments.
We consider four categories:
\emph{safety} (collisions and time-to-collision risk),
\emph{rule} (drivable area, driving direction and speed limit compliance),
\emph{progress}, and
\emph{comfort}.
Based on the pretrained planner's closed-loop driving metrics, we partition the training scenarios into four disjoint subsets $\{\mathcal C_k\}_{k=1}^{4}$ according to their dominant failure modes.
Each expert $T_k$ is initialized from the pretrained planner $\pi_{\mathrm{base}}$ and fine-tuned on its corresponding subset $\mathcal C_k$ using \cref{alg:sod_rl}.
All experts share the same reward function, with specialization arising from failure-specific scenarios rather than handcrafted expert-specific rewards.
This decouples the optimization of distinct driving capabilities and encourages complementary expert behaviors.

\paragraph{Closed-loop student rollouts.}
Unlike image generation, where OPD operates within the generative process, autonomous driving additionally involves sequential environment interaction.
We therefore collect student-induced states at both environment and flow levels.

The student is initialized from $\pi_{\mathrm{base}}$ and performs closed-loop rollouts using reference parameters $\hat\theta$.
At each environment step $t$, the student samples an initial flow state $\mathbf x^S_{t,0}\triangleq\mathbf z_{t}\sim\mathcal N(\mathbf 0,I)$ and generates intermediate flow states via uniform-step Euler integration:
\begin{equation}
    \mathbf{x}_{t,j+1}^{S}
    =\mathbf{x}_{t,j}^{S}
    +\Delta u\,v_{\hat{\theta}}(\mathbf{x}_{t,j}^{S},u_j;o_t),
    \quad j=0,\ldots,J-1,
    \label{eq:student_flow}
\end{equation}
where $J$ denotes the number of flow integration steps, $u_j=j/J$, and $\Delta u=1/J$.
The generated trajectory $\hat{\mathbf p}^{S}_t=\mathbf x^S_{t,J}$ is executed, yielding
\begin{equation}
    s_{t+1}\sim P\left(\cdot\mid s_t,\hat{\mathbf p}^{S}_t\right),
    \label{eq:collect}
\end{equation}
where $P$ is the closed-loop environment transition kernel.
These rollouts capture both the environment states induced by the student's driving decisions (\cref{eq:collect}) and the intermediate flow states during trajectory generation (\cref{eq:student_flow}).

\paragraph{Flow-based distillation objective.}
At each student-visited environment state of a scenario, the corresponding expert provides supervision along the student's flow states.
Deriving from the transition-matching formulation of DiffusionOPD~\cite{li2026diffusionopd}, we distill expert capabilities by local velocity-field matching. Let $\mathbf v_{T_k}$ denote the velocity field of expert $T_k$, which supervises student rollouts collected from scenarios in $\mathcal C_k$. The distillation objective is
\begin{equation}
    \mathcal L_{\mathrm{OPD}}(\theta;\hat\theta)
    =\mathbb E_{
    \substack{
    k\sim\mathcal U(\{1,\ldots,4\})\\
    s_t\sim d_{\pi_{\hat\theta}}^{(k)},\;\mathbf z_t\sim p(\mathbf z)
    }}
    \left[
    \frac{1}{J}\sum_{j=0}^{J-1}
    \left\|
    \mathbf v_\theta(\mathbf x^S_{t,j},u_j;o_t)
    -\mathbf v_{T_k}(\mathbf x^S_{t,j},u_j;o_t)
    \right\|_2^2
    \right],
    \label{eq:opd_loss}
\end{equation}
\par\vspace{-7pt}\noindent
\begin{minipage}[c]{0.40\linewidth}
\setlength{\parskip}{5.5pt}
where $\mathbf x^S_{t,j}$ denotes the student flow state collected by $\pi_{\hat\theta}$, and $d_{\pi_{\hat\theta}}^{(k)}$ denotes the closed-loop environment-state distribution induced by the student on scenarios from $\mathcal C_k$.

During updates, the teacher parameters are frozen and gradients propagate only through the student's local velocity predictions at stored flow states.
This bypasses explicit policy density evaluation and differentiation through the numerical solver.
To balance supervision across experts, each training batch contains an equal number of scenarios sampled from the four failure-mode subsets. The full procedure is summarized in \cref{alg:driveopd}.
\end{minipage}\hfill%
\begin{minipage}[c]{0.57\linewidth}
  \hrule height 0.8pt\vspace{2pt}
  \captionsetup{type=algorithm,font=footnotesize,labelfont=bf,skip=2pt,singlelinecheck=false}
  \captionof{algorithm}{DriveOPD}\label{alg:driveopd}
  \vspace{1pt}\hrule height 0.4pt\vspace{2pt}
  \scriptsize\setlength{\baselineskip}{8.9pt}
  \begin{algorithmic}[1]
  \Require Pretrained $\pi_{\mathrm{base}}$, simulator $\mathcal E$, envs $M$, scenarios $\mathcal D$, iters $N$, flow steps $J$, epochs $K$, horizon $H$
  \Ensure Unified planner $\pi_\theta$
  \Statex \textbf{Stage 1: Specialized Expert Training}
  \State Evaluate $\pi_{\mathrm{base}}$ on $\mathcal D$ in closed-loop sim.
  \State Partition $\mathcal D$ into $\{\mathcal C_k\}_{k=1}^{4}$ by failure mode
  \For{$k=1,\ldots,4$}
      \State $T_k\gets\pi_{\mathrm{base}}$; fine-tune on $\mathcal C_k$ (\cref{alg:sod_rl})
  \EndFor
  \State Freeze all experts $\{T_k\}_{k=1}^{4}$
  \Statex \textbf{Stage 2: Closed-Loop Multi-Teacher OPD}
  \State Initialize student $\pi_\theta\gets\pi_{\mathrm{base}}$
  \For{$i=1,\ldots,N$}
      \State $\hat\theta\gets\theta$, $\mathcal B\gets\emptyset$
      \State Allocate $M/4$ envs to each subset $\mathcal C_k$
      \ForAll{parallel environments}
          \State $s_0\sim\mathcal E.\mathrm{reset}()$
          \For{$t=0,\ldots,H-1$}
              \State Extract $o_t$ from $s_t$; $\mathbf x^S_{t,0}\sim\mathcal N(\mathbf 0,I)$
              \State Generate $\{\mathbf x^S_{t,j}\}_{j=1}^{J}$ via Eq.~\eqref{eq:student_flow}
              \State $s_{t+1}\gets\mathcal E.\mathrm{step}(\mathbf x^S_{t,J})$
              \State Store $(o_t,\{{\mathbf x}^S_{t,j}\}_{j=0}^{J-1},k)$ in $\mathcal B$
          \EndFor
      \EndFor
      \State Query $T_k$ at stored $(\mathbf x^S_{t,j},u_j;o_t)$
      \For{$e=1,\ldots,K$}
          \State Update $\theta$ by minimizing Eq.~\eqref{eq:opd_loss}
      \EndFor
  \EndFor
  \State \Return $\pi_\theta$
  \end{algorithmic}
  \vspace{2pt}\hrule height 0.8pt
\end{minipage}\par\vspace{-8pt}

\section{Experiments}
\label{sec:exp}

Our experiments aim to answer four key questions:
(1) Can DriveOPD achieve superior closed-loop planning performance across benchmarks? (\cref{sec:exp_main})
(2) Does structured exploration improve sample quality, effectiveness, and RL fine-tuning performance? (\cref{sec:exp_sod})
(3) Can failure-specific RL produce complementary experts, and can their capabilities be effectively consolidated into a single planner? (\cref{sec:exp_opd})
(4) How does closed-loop OPD compare with alternative distillation strategies, and how do its key design choices affect performance? (\cref{sec:exp_opd} and \cref{sec:exp_ablation})

\subsection{Experiment Setup}
\label{sec:exp_setup}

\paragraph{Dataset and benchmarks.}
We train and evaluate DriveOPD on nuPlan~\cite{caesar2021nuplan}, a large-scale real-world driving dataset with a closed-loop simulation framework.
Following PlannerRFT~\cite{li2026plannerrft}, we use 24,691 training scenarios in which the pretrained planner achieves a closed-loop score below 90 for both RL fine-tuning and OPD.
Each scenario is simulated in both the non-reactive (NR) setting, where surrounding agents replay their logs, and the reactive (R) setting, where they follow the IDM~\cite{treiber2000congested}.
We evaluate on Val14~\cite{dauner2023parting} and Test14-hard~\cite{cheng2024rethinking} in both settings.
To assess robustness in long-tail scenarios, we further evaluate on interPlan~\cite{hallgarten2024can}, which contains rare and highly interactive scenarios in the R setting.
We report both its interPlan10 split (80 scenarios) and the full benchmark (335 scenarios).
The closed-loop score ranges from 0 to 100 and aggregates eight metrics: at-fault collisions (NC), time-to-collision (TTC), drivable-area compliance (DAC), driving-direction compliance (DDC), speed-limit compliance (Speed), making progress (MP), ego progress (EP), and comfort.

\paragraph{Baselines.}
We compare \textbf{DriveOPD} with rule-based planners and learning-based planners trained by IL or fine-tuned by RL.
We additionally train a \textbf{Joint RL} baseline using \cref{alg:sod_rl} on all training scenarios.
It shares the pretrained planner, reward, and exploration strategy with the experts.
For a fair comparison, Joint RL adopts the same scenario sampling strategy as DriveOPD.

\paragraph{Implementation details.}
We use a flow-matching planner which is pretrained by IL on nuPlan logs and initializes the experts, the Joint RL baseline, and the OPD student.
The experts and Joint RL are trained with PPO.
Exploration noise is used only during RL rollouts, while evaluation and OPD rollouts execute unperturbed trajectories.

\begin{table}[t]
  \centering
  \small
  \caption{\textbf{Closed-loop planning results on nuPlan and interPlan.}
  The \best{\textbf{best}} and \second{\underline{second-best}} learning-based results are highlighted in blue (bold) and gray (underlined), respectively. \textbf{Joint RL} denotes a generalist jointly optimized on all training scenarios using our RL approach. ``--'' denotes unavailable results.}
  \label{tab:main}
  \setlength{\tabcolsep}{4.5pt}
  \renewcommand{\arraystretch}{1.12}
  \begin{tabular}{@{}llcccccc@{}}
    \toprule
    \multirow{2}{*}{Planner} &
    \multirow{2}{*}{Paradigm} &
    \multicolumn{2}{c}{Val14} &
    \multicolumn{2}{c}{Test14-hard} &
    \multicolumn{2}{c}{interPlan (R)} \\
    \cmidrule(lr){3-4}
    \cmidrule(lr){5-6}
    \cmidrule(lr){7-8}
    & & NR & R & NR & R & interPlan10 & Full \\
    \midrule
    \textcolor{gray}{Log-replay~\cite{caesar2021nuplan}} &
    \textcolor{gray}{Expert} &
    \textcolor{gray}{93.53} &
    \textcolor{gray}{80.32} &
    \textcolor{gray}{85.96} &
    \textcolor{gray}{68.80} &
    \textcolor{gray}{--} &
    \textcolor{gray}{--} \\
    \midrule
    IDM~\cite{treiber2000congested} & Rule-based &
    75.60 & 77.33 & 56.15 & 62.26 & 37.82 & 47.07 \\
    PDM-Closed~\cite{dauner2023parting} & Rule-based &
    92.84 & 92.12 & 65.08 & 75.19 & 43.61 & 69.64 \\
    \midrule
    PDM-Open~\cite{dauner2023parting} & IL &
    53.53 & 54.24 & 33.51 & 35.83 & 11.47 & 26.22 \\
    UrbanDriver~\cite{scheel2022urban} & IL &
    68.57 & 64.11 & 50.40 & 49.95 & 9.98 & 5.56 \\
    GameFormer~\cite{huang2023gameformer} & IL &
    13.32 & 8.69 & 7.08 & 6.69 & 6.24 & 11.07 \\
    PlanTF~\cite{cheng2024rethinking} & IL &
    84.27 & 76.95 & 69.70 & 61.61 & 33.70 & 47.70 \\
    PLUTO~\cite{cheng2024pluto} & IL &
    88.89 & 78.11 & 70.03 & 59.74 & 22.69 & 58.47 \\
    Diffusion Planner~\cite{zheng2025diffusion} & IL &
    89.87 & 82.80 & 75.99 & 69.22 & 32.28 & 52.90 \\
    Flow Planner~\cite{tan2026flow} & IL &
    90.43 & 83.31 & 76.47 & 70.42 & 30.54 & 61.82 \\
    DriveMLP~\cite{canevaro2026drivemlp} & RL &
    90.38 & 86.51 & 76.68 & 74.50 & 37.07 & 58.43 \\
    PlannerRFT~\cite{li2026plannerrft} & RL &
    89.96 & 84.46 & 77.16 & 72.21 & -- & -- \\
    Plan-R1~\cite{tang2026plan} & RL &
    88.98 & \best{\textbf{87.69}} & 77.45 & \second{\underline{77.20}} &
    40.95 & 58.01 \\
    \midrule
    \textbf{Joint RL (ours)} & RL &
    \second{\underline{91.02}} &
    86.31 &
    \second{\underline{80.45}} &
    76.66 &
    \second{\underline{42.03}} &
    \second{\underline{67.68}} \\
    \textbf{DriveOPD (ours)} & OPD &
    \best{\textbf{92.04}} &
    \second{\underline{87.39}} &
    \best{\textbf{82.29}} &
    \best{\textbf{79.48}} &
    \best{\textbf{44.36}} &
    \best{\textbf{68.91}} \\
    \bottomrule
  \end{tabular}
\end{table}

\subsection{Main Results}
\label{sec:exp_main}

\paragraph{Closed-loop planning performance.}
As shown in \cref{tab:main}, DriveOPD achieves the best overall performance, demonstrating strong closed-loop planning capabilities across benchmarks.
On nuPlan Test14-hard, DriveOPD outperforms the strongest prior learning-based method (Plan-R1) by \textbf{4.84/2.28} points (NR/R), highlighting its effectiveness in challenging driving scenarios.
The results on interPlan further demonstrate its ability to handle complex interactive scenarios and generalize to out-of-distribution scenarios.
Compared with Joint RL, DriveOPD achieves consistent improvements of 1.84/2.82 points on Test14-hard and 1.02/1.08 points on Val14 (NR/R), suggesting that consolidating RL specialists through closed-loop OPD is more effective than jointly optimizing heterogeneous driving capabilities within a single policy.
Notably, Joint RL also demonstrates superior overall performance among RL planners, highlighting the effectiveness of our RL approach.

\begin{figure}[t]
  \centering
  \includegraphics[width=\linewidth]{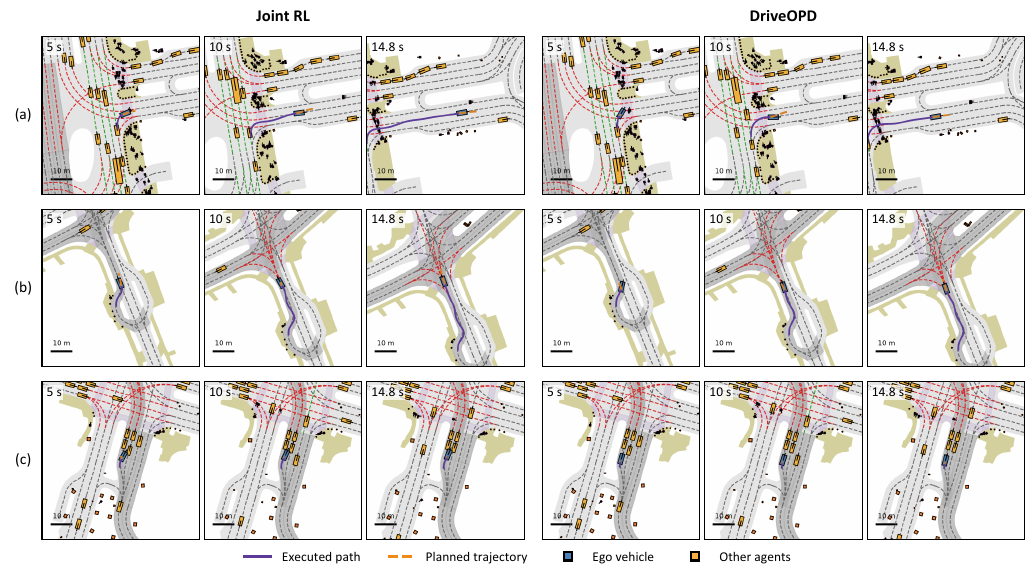}
  \caption{\textbf{Closed-loop comparison of Joint RL and DriveOPD on Test14-hard (R).}
  Both planners start from the same logged state, with three frames shown per scenario.
  Purple lines indicate executed ego paths, while orange dashed lines show planned trajectories.
  (a) Waiting for a pedestrian to cross.
  (b) Starting left turn.
  (c) Driving near multiple vehicles.}
  \label{fig:qualitative}
\end{figure}

\paragraph{Qualitative results.}
\cref{fig:qualitative} visualizes three challenging Test14-hard scenarios.
In (a), Joint RL collides with a crossing pedestrian, whereas DriveOPD maintains a clearance of 0.92\,m.
In (b), Joint RL leaves the drivable area by up to 0.77\,m during a left turn, while DriveOPD stays within it.
In (c), Joint RL collides with an adjacent vehicle, whereas DriveOPD maintains a clearance of 0.64\,m.

\subsection{Structured Exploration for RL Fine-tuning}
\label{sec:exp_sod}

\begin{figure}[t]
  \centering
  \includegraphics[width=\linewidth]{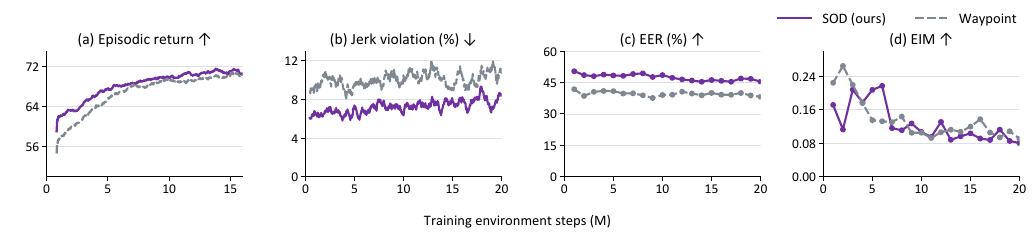}
  \caption{\textbf{Comparison of waypoint-space and SOD-space exploration during RL fine-tuning.}
  (a) Episodic return.
  (b) Jerk violation rate.
  (c) Effective exploration rate (EER).
  (d) Effective improvement magnitude (EIM).}
  \label{fig:sod}
\end{figure}

\paragraph{Training efficiency and planning performance.}
We compare SOD-space exploration with direct waypoint-space exploration under identical settings.
As shown in \cref{fig:sod}(a), SOD enables faster policy improvement. Despite comparable final returns, SOD achieves substantially higher closed-loop planning scores on Test14-hard, outperforming waypoint exploration by \textbf{2.85/2.67} points (NR/R) (\cref{tab:sod}).
Our approach also outperforms PlannerRFT with fewer environment interactions (16M vs.\ 40M), despite the latter employing a dedicated exploration branch and a larger model.
We adopt the resulting SOD-fine-tuned planner as our \textbf{Joint RL} baseline.

\paragraph{Kinematic feasibility.}
SOD exploration produces trajectories with fewer kinematic violations.
The average jerk violation rate decreases from 10.03\% to 7.23\%, remaining lower throughout training (\cref{fig:sod}(b)).
Similar reductions are observed for acceleration (3.44\% to 2.62\%) and yaw rate (3.24\% to 2.31\%).
This suggests that SOD exploration better preserves temporal consistency and produces more kinematically plausible trajectories.

\paragraph{Exploration effectiveness.}
We further evaluate whether exploration discovers beneficial policy deviations using the effective exploration rate (EER) and effective improvement magnitude (EIM).
EER measures the fraction of perturbed rollouts that outperform the reference policy, while EIM measures their average positive return gain.
As shown in \cref{fig:sod}(c)--(d), SOD consistently achieves a higher EER (47.4\% vs.\ 39.6\% on average), while maintaining comparable EIM.
This indicates that SOD discovers beneficial actions more frequently without sacrificing their improvement magnitude, contributing to faster RL convergence and stronger planning performance.
The gradual decline in both metrics is consistent with policy improvement, as further gains become increasingly difficult to achieve.

\begin{table}[b]
  \centering
  \begin{minipage}[c]{0.47\linewidth}
    \centering
    \captionsetup{type=table,font=footnotesize,labelfont=normalfont,skip=4pt}
    \captionof{table}{\textbf{RL fine-tuning performance on Test14-hard with different exploration strategies.}
    SOD denotes second-order-difference space.}
    \label{tab:sod}
    \footnotesize
    \setlength{\tabcolsep}{3.5pt}
    \renewcommand{\arraystretch}{1.15}
    \resizebox{\linewidth}{!}{%
    \begin{tabular}{@{}lccc@{}}
      \toprule
      Exploration strategy & NR & R & Steps \\
      \midrule
      \textcolor{gray}{Pretrained} & \textcolor{gray}{76.50} & \textcolor{gray}{74.49} & -- \\
      Waypoint, tangent--normal & 77.60 & 73.99 & 16M \\
      SOD, ego-centric & 79.36 & 76.07 & 16M \\
      SOD, tangent--normal (ours) & \textbf{80.45} & \textbf{76.66} & 16M \\
      \midrule
      PlannerRFT~\cite{li2026plannerrft} & 77.16 & 72.21 & 40M \\
      \bottomrule
    \end{tabular}}
  \end{minipage}
  \hfill
  \begin{minipage}[c]{0.50\linewidth}
    \centering
    \includegraphics[width=\linewidth]{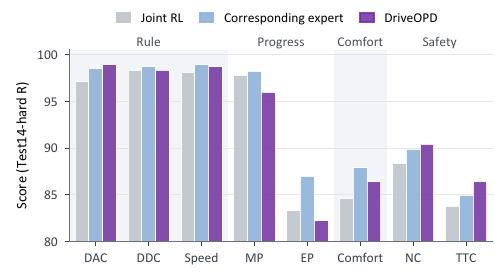}
    \captionsetup{type=figure,font=footnotesize,labelfont=normalfont,skip=4pt}
    \captionof{figure}{\textbf{Metric-wise comparison on Test14-hard (R).}
    Metrics are grouped by targeted driving capability, each associated with a specialized expert.}
    \label{fig:experts}
  \end{minipage}
\end{table}

\subsection{Closed-Loop Multi-Teacher OPD}
\label{sec:exp_opd}

\paragraph{Expert specialization and capability consolidation.}
We first examine whether failure-specific RL yields specialized driving capabilities.
As shown in \cref{fig:experts}, each expert outperforms Joint RL on all metrics associated with its targeted failure mode.
For instance, the progress and comfort experts improve EP and comfort by 3.7 and 3.3 points, respectively.
These targeted improvements are achieved with only 2M--10M environment interactions per expert.
However, individual experts generally achieve lower overall planning scores than Joint RL (\cref{tab:experts}), highlighting the trade-offs among driving capabilities and motivating their consolidation.

DriveOPD effectively consolidates these complementary capabilities into a unified planner, outperforming both individual experts and Joint RL.
Notably, DriveOPD surpasses the corresponding experts on DAC, NC, and TTC, yielding gains beyond individual specialization.
Compared with Joint RL, DriveOPD improves rule compliance, safety, and comfort, with some trade-offs in progress-related metrics.
These results highlight the benefits of decoupling specialized policy improvement from capability consolidation.

\begin{table}[t]
  \centering
  \begin{minipage}[t]{0.485\linewidth}
    \centering
    \captionsetup{font=footnotesize,labelfont=normalfont,skip=4pt}
    \caption{\textbf{Specialized experts and unified planners on Test14-hard.}
    For DriveOPD, 8M steps refer to closed-loop distillation.}
    \label{tab:experts}
    \footnotesize
    \setlength{\tabcolsep}{2.5pt}
    \renewcommand{\arraystretch}{1.22}
    \resizebox{\linewidth}{!}{%
    \begin{tabular}{@{}lcccccc@{}}
      \toprule
      & \multicolumn{4}{c}{Specialized Experts}
      & \multirow{2}{*}{Joint RL}
      & \multirow{2}{*}{DriveOPD} \\
      \cmidrule(lr){2-5}
      & Rule & Progress & Comfort & Safety & & \\
      \midrule
      NR & 76.49 & 78.86 & 72.36 & 79.58 & 80.45 & \textbf{82.29} \\
      R  & 75.62 & 76.14 & 71.22 & 76.68 & 76.66 & \textbf{79.48} \\
      Steps & 6M & 6M & 2M & 10M & 16M & 8M \\
      \bottomrule
    \end{tabular}}
  \end{minipage}
  \hfill
  \begin{minipage}[t]{0.485\linewidth}
    \centering
    \captionsetup{font=footnotesize,labelfont=normalfont,skip=4pt}
    \caption{\textbf{Distillation strategies on Test14-hard.}
    Env.\ states denote whose visited states are used for supervision.}
    \label{tab:onpolicy}
    \footnotesize
    \setlength{\tabcolsep}{2.5pt}
    \renewcommand{\arraystretch}{1.12}
    \resizebox{\linewidth}{!}{%
    \begin{tabular}{@{}lccccc@{}}
      \toprule
      Method & Env.\ states & Labels & NR & R & Steps \\
      \midrule
      \textcolor{gray}{Pretrained} & -- & -- & \textcolor{gray}{76.50} & \textcolor{gray}{74.49} & -- \\
      Open-loop SFT & logs & logs & 79.85 & 71.88 & 9M \\
      Flow-only OPD & logs & experts & 79.83 & 76.08 & 6M \\
      Off-policy dist. & experts & experts & 79.41 & 78.46 & 8M \\
      On-policy (ours) & student & experts & \textbf{82.29} & \textbf{79.48} & 8M \\
      \bottomrule
    \end{tabular}}
  \end{minipage}
\end{table}

\paragraph{Closed-loop on-policy distillation.}
We compare distillation strategies for capability consolidation in \cref{tab:onpolicy}.
Open-loop SFT on human demonstrations improves NR by 3.35 points but degrades R by 2.61 points, revealing its limitations under closed-loop interaction.
Using the same expert supervision, off-policy distillation on teacher-visited states underperforms DriveOPD by 2.88/1.02 points (NR/R). This highlights the importance of supervising the student on its own induced states.
Flow-only OPD supervises the student along its own flow states but at logged driving environment states.
It underperforms DriveOPD by 2.46/3.40 points (NR/R), suggesting that on-policy supervision within the generative process alone is insufficient to address closed-loop distribution shift.
Together, these results support the effectiveness of closed-loop OPD, which provides expert supervision at both student-induced environment states and intermediate flow states.

\subsection{Ablation Study}
\label{sec:exp_ablation}

\paragraph{Scenario sampling.}
We compare teacher-balanced sampling with sampling from the natural scenario distribution and a variant that prioritizes scenarios with high expert scores and large improvements over the pretrained planner.
Teacher-balanced sampling achieves the best performance, outperforming natural sampling by 0.26/0.98 points (NR/R) with half the environment interactions (\cref{tab:ablation}).

\noindent
\begin{minipage}[c]{0.485\linewidth}
\paragraph{Rollout length.}
In LLMs, the teacher's advantage diminishes as student-generated prefixes grow~\cite{li2026rethinking}.
We examine this effect in closed-loop driving by truncating student rollouts at 5\,s or 7.5\,s before resetting to logged states.
Both variants underperform full-length rollouts (15\,s), showing the value of supervision at later student-induced states.

\smallskip
\paragraph{Scenario partition.}
We evaluate alternative partitions based on nuPlan scenario types and trajectory clustering. Our strategy performs best, suggesting that failure-mode grouping yields more complementary experts than grouping them by scenario semantics or trajectory similarity.
\end{minipage}\hfill%
\begin{minipage}[c]{0.485\linewidth}
  \centering
  \footnotesize
  \captionsetup{type=table,font=footnotesize,labelfont=normalfont,skip=4pt}
  \caption{\textbf{Ablations on Test14-hard.}}
  \label{tab:ablation}
  \setlength{\tabcolsep}{2pt}
  \renewcommand{\arraystretch}{1.45}
  \begin{tabular}{@{}llccc@{}}
    \toprule
    Ablation & Variant & NR & R & Steps \\
    \midrule
    \multirow{3}{*}{Sampling}
    & Natural distribution & 82.03 & 78.50 & 16M \\
    & Score/gain-weighted & 81.06 & 78.54 & 6M \\
    & Teacher-balanced (ours) & \textbf{82.29} & \textbf{79.48} & 8M \\
    \midrule
    \multirow{3}{*}{Rollout length}
    & 5\,s & 80.39 & 78.71 & 10M \\
    & 7.5\,s & 81.40 & 78.55 & 10M \\
    & 15\,s (ours) & \textbf{82.29} & \textbf{79.48} & 8M \\
    \midrule
    \multirow{3}{*}{Partition}
    & Scenario type & 80.69 & 77.19 & 10M \\
    & Trajectory clustering & 79.71 & 78.05 & 10M \\
    & Failure mode (ours) & \textbf{82.29} & \textbf{79.48} & 8M \\
    \bottomrule
  \end{tabular}
\end{minipage}\par

\section{Conclusion}
\label{sec:conclusion}

We propose \textbf{DriveOPD}, an efficient framework for closed-loop post-training of flow-matching driving planners.
Structured exploration enables efficient RL fine-tuning, allowing specialized experts to address distinct failure modes.
Their complementary capabilities are then consolidated into a single deployable planner through closed-loop multi-teacher OPD, with expert supervision at both student-induced environment states and intermediate flow states.
Flow-based optimization avoids backpropagation through full flow integration, reducing computational overhead.
DriveOPD achieves state-of-the-art planning performance on nuPlan and interPlan.

\bibliographystyle{unsrtnat}
{\footnotesize\bibliography{main}}

\end{document}